%% file: arxiv.tex
\PassOptionsToPackage{hyphens}{url}
\documentclass[10pt,twocolumn,letterpaper]{article}
\IfFileExists{latexml.sty}{\usepackage{latexml}}{\let\iflatexml\iffalse}
\iflatexml
\usepackage{graphicx,amsmath,amssymb,booktabs,multirow,xcolor,xspace}
\usepackage[numbers,sort&compress]{natbib}
\usepackage{cleveref}
\else
\usepackage[pagenumbers]{cvpr}
\fi
\input{preamble}
\definecolor{cvprblue}{rgb}{0.21,0.49,0.74}
\usepackage[pagebackref,breaklinks,colorlinks,allcolors=cvprblue]{hyperref}

\title{JanusWorld: Your World Generator is Also a World Memorizer}
\author{Zhengxuan Wei$^{1,*}$, Hanzhuo Huang$^{2,*}$, Xinghui Li$^{3,{\ddagger}}$, Xu Guo$^{3}$\\
Xunzhi Xiang$^{1}$, Shengbin Guo$^{1}$, Shaofeng Zhang$^{4}$, Qi Fan$^{1,{\dagger}}$\\[0.6em]
$^1$Nanjing University \quad $^2$ShanghaiTech University\\
$^3$Tsinghua University \quad $^4$University of Science and Technology of China\\[0.4em]
$^*$Equal contribution. $^{\dagger}$Corresponding author. $^{\ddagger}$Project lead.}

\begin{document}
\maketitle
\iflatexml
\newenvironment{teaserfigure}{\begin{figure}}{\end{figure}}
\newcommand{\teasercaption}{\caption}
\else
\newenvironment{teaserfigure}{\setlength{\stripsep}{4pt}\begin{strip}}{\vspace*{10pt}\end{strip}}
\newcommand{\teasercaption}{\captionsetup{hypcap=false,skip=4pt}\captionof{figure}}
\fi
\begin{teaserfigure}
    \centering
    \includegraphics[width=\linewidth]{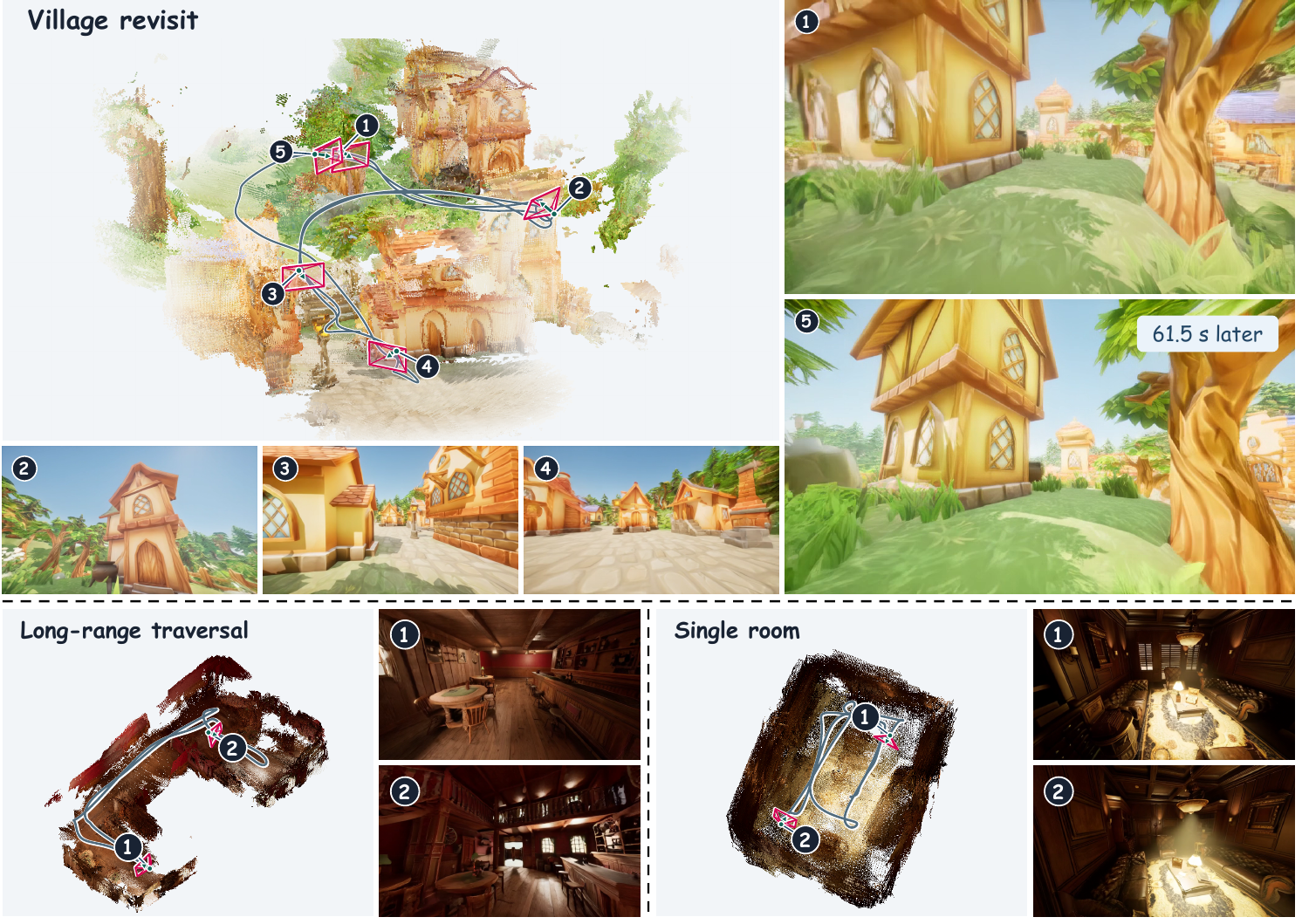}
    \teasercaption{We present \textbf{\methodname{}}, which preserves scene appearance and spatial layout across exploration and revisits.
    The examples show a village revisited after about a minute, long-range indoor traversal, and opposing views of a room.
    Numbered markers link video frames to camera locations in the 3D views, with curves tracing the camera paths.}
    \label{fig:teaser}
\end{teaserfigure}
\begin{figure*}[!t]
    \centering
    \includegraphics[width=\textwidth]{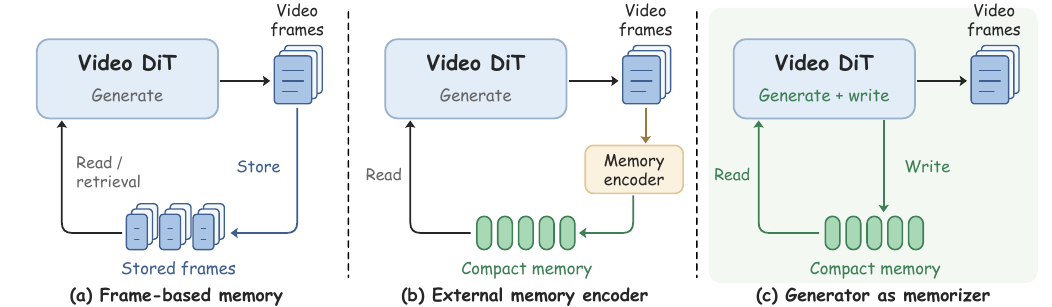}
    \caption{Memory formation in video world models. \textbf{(a)} Generated frames are retained as visual memory. \textbf{(b)} A separate encoder transforms them into compact memory. \textbf{(c)} \methodname{} uses the generator itself to produce video and write compact memory in the final denoising call. Memory conditions subsequent generation in all three designs.}
    \label{fig:memory_design}
\end{figure*}

\input{sec/0_abstract}
\input{sec/1_introduction}

\input{sec/2_related_work}
\input{sec/3_method}

\input{sec/4_experiments}
\input{sec/5_conclusion}

\section*{LLM Usage Statement}
During the preparation of this paper, the authors used OpenAI ChatGPT to assist with code development and polish the manuscript.
Specifically, ChatGPT helped implement portions of the utility code and improve the clarity and fluency of the writing while preserving its intended meaning.
The authors independently developed the paper's core ideas, conducted all analyses, and drew all conclusions.

{\small
\bibliographystyle{ieeenat_fullname}
\bibliography{references}
}
\end{document}

%% file: preamble.tex
\iflatexml
\else
\usepackage{cuted}
\usepackage{stfloats}
\usepackage{multirow}
\usepackage{caption}
\fi
\newcommand{\methodname}{JanusWorld\xspace}

%% file: sec/0_abstract.tex
\begin{abstract}
Video world models must preserve scene content throughout camera exploration and revisits.
Existing methods retain selected historical frames or compress history with a separate encoder.
Frame selection relies on predefined rules that may omit information needed for subsequent generation, while separate encoders require aligning their outputs with the generator's feature space.
In contrast to these approaches, our core idea is to make the world generator its own memorizer.
Memory writing and reading share a pretrained video diffusion transformer, so memory is formed within the feature space of the model that later uses it for generation.
Its generative priors from large-scale video pretraining help compress history into representations suited to generation, while sharing reuses the generator's full capacity without additional memory encoder parameters.
We introduce \methodname{} with a two-pass training strategy that encodes historical chunks independently in parallel, then uses their accumulated memory for joint prediction and reconstruction to learn both the retention and use of historical information.
At inference, the final denoising call integrates memory compression into generation by producing both video and compact memory without a separate encoding pass.
On MBench, \methodname{} outperforms the strongest baseline by 7.56 points.
On MIND, it reduces LPIPS by 16.7\% over the strongest LPIPS baseline.
Our project page is available at \href{https://nagara214.github.io/JanusWorld/}{nagara214.github.io/JanusWorld}.
\end{abstract}

%% file: sec/1_introduction.tex
\section{Introduction}
\label{sec:introduction}

Video world models use video generative models to produce future visual observations conditioned on action sequences or camera motion.
Beyond generating plausible responses to these controls, they should maintain consistency with previously observed scene content.
When a camera revisits a scene, its appearance and layout should remain consistent with prior observations, as illustrated in \cref{fig:teaser}. Reappearing objects should retain their identity and persistent attributes. These requirements extend beyond local temporal continuity to consistency with observations that have left the model’s active context.
As generation proceeds, accessing the full visual history becomes increasingly costly, while restricting access to recent observations removes evidence needed for long-range consistency.
This calls for compact, persistent memory that remains available to subsequent generation.

Prior work has explored two routes toward persistent memory, direct retention of past frames and learned encoding of visual history into compact representations.
As shown in Figure~\ref{fig:memory_design}(a), methods that retain past frames extend the memory context with selected past observations to help maintain consistency during subsequent generation~\cite{lingbotworld,matrixgame2}.
They can select frames according to a temporal policy, such as a sliding window or fixed-interval sampling, or retrieve them using camera-based criteria such as camera position and field-of-view overlap~\cite{matrixgame3,worldplay,worldmem,contextasmemory}.
These fixed rules can miss context needed for later generation or retrieve misleading observations when occlusion, viewing distance, or cross-view overlap changes.
For learned history encoding, many recent methods use a separate memory encoder to aggregate historical video into compact memory tokens and feed them to the generator as conditioning, as shown in Figure~\ref{fig:memory_design}(b)~\cite{wei2026gimworld,car,worldcrafter,infiniteworld,hydra}.
In this design, the memory encoder reduces reliance on these fixed rules but introduces the challenge of aligning its outputs with the video DiT's visual feature space.
A mismatch can limit the generator's ability to use the historical cues retained in memory during denoising.
The encoder must also balance the capacity needed to represent complex scenes against the parameters of a larger network.

In contrast to these approaches, our core idea is to make the world generator its own memorizer.
As shown in Figure~\ref{fig:memory_design}(c), a single pretrained video DiT writes compact memory from past observations and reads it to generate subsequent chunks.
Writing and reading share the same pretrained DiT parameters, so memory is formed within the feature space of the model that later uses it for generation.
Generative priors learned during large-scale video pretraining further help the DiT compress historical observations into representations suited to subsequent generation.
The generation objective jointly shapes what the model retains and how it reads that information.
Sharing also lets memory writing use the full capacity of the generator without the parameter cost of an additional encoder.

We introduce \methodname{}, which adapts a pretrained video diffusion transformer (Video DiT) for memory writing and memory-conditioned generation.
Learnable tokens aggregate each historical chunk into a compact memory block, and the same DiT reads the accumulated bank to denoise subsequent chunks.
To support long histories and parallel training, our two-pass strategy first encodes historical chunks independently in parallel, then reads their compact memories for joint future prediction and historical reconstruction.
These complementary objectives train memory to preserve observed content and support subsequent generation.
At inference, the final denoising call produces both video and compact memory, folding memory compression into generation without a separate encoding pass.

Our contributions are summarized as follows:
\begin{itemize}
    \item We introduce \methodname{}, a unified video diffusion model that learns memory encoding and memory-conditioned generation within the same DiT, producing persistent memory for subsequent generation.
    \item We introduce a two-pass training strategy for parallel chunk-wise memory writing and long-history memory readout, and integrate inference-time memory writing into the final denoising step of each chunk.
    \item Experiments show that \methodname{} outperforms evaluated baselines on memory tasks across benchmarks, particularly for scene consistency over long horizons.
\end{itemize}

%% file: sec/2_related_work.tex
\section{Related Work}
\label{sec:related_work}

\subsection{Video World Models}
World models learn environment dynamics to predict future states for interaction and decision making~\cite{worldmodels,dreamerv3}. Recent video world models represent these predictions as controllable visual rollouts, using learned actions or camera motion to support exploration of generated environments~\cite{genie,gameengine,gamefactory,vid2world,yume,matrixgame2,lingbotworld,worldplay}. Camera-conditioned video generation provides complementary control over viewpoint changes through pose conditioning and camera-aware positional encodings~\cite{motionctrl,cameractrl,cameractrl2,recammaster,prope,ucpe}.

Long-horizon interaction builds on methods for extending generation beyond a model's native clip length. Noise rescheduling, denoising queues, and chunk continuation extend pretrained generators, while causal diffusion training and rollout-aware objectives support streaming synthesis over longer sequences~\cite{freenoise,fifo,streamingt2v,chen2024diffusionforcing,causvid,skyreelsv2,magi1,huang2025selfforcing,historyguidance,rollingforcing,longlive}. As interaction continues, the model must use earlier observations after they have left the active context. Memory benchmarks evaluate this ability through revisits, action-conditioned prediction, and online exploration~\cite{zhang2026mbench,ye2026mind,worldprobe}.

\begin{figure*}[!t]
    \centering
    \includegraphics[width=0.95\textwidth]{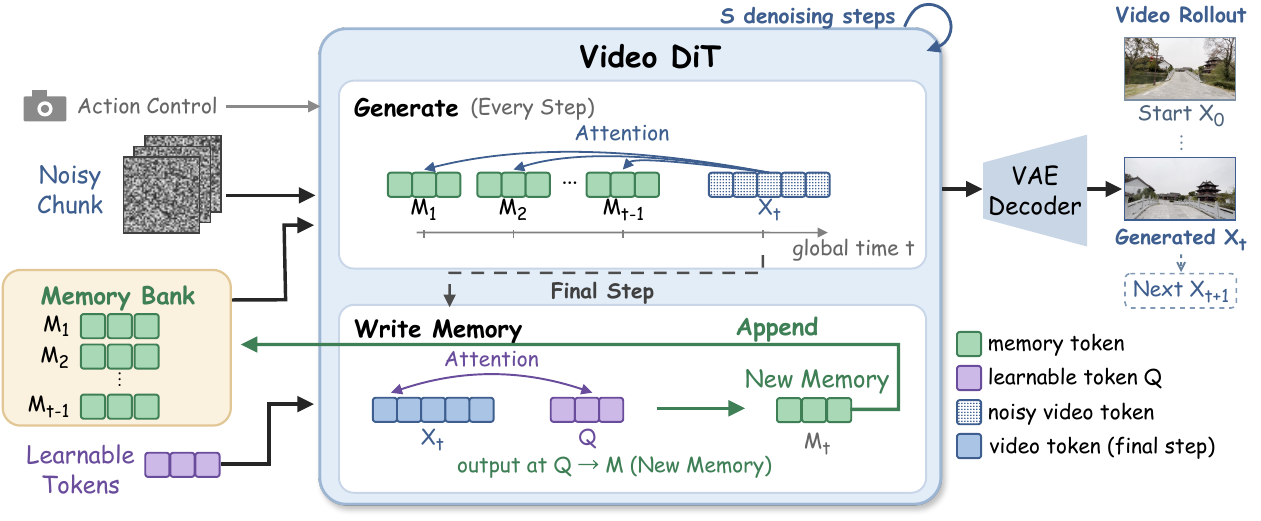}
    \caption{Generation and memory writing in \methodname{}. At each denoising step, the video DiT reads the memory bank to generate the current chunk under action control. In the final call, learnable tokens aggregate the current chunk into compact memory, which is appended to the bank for subsequent generation. Both operations share the same DiT parameters.}
    \label{fig:pipeline}
\end{figure*}

\subsection{Memory for Persistent World Generation}
Persistent memory is essential for world models that must preserve scene identity throughout long-horizon interaction. Existing methods explore how to retain historical information and expose it to the generator, ranging from directly readable visual evidence to learned internal representations.

Visual-state memory retains historical observations or visual features for subsequent generation.
Streaming world models retain historical attention keys and values as context for subsequent generation~\cite{matrixgame2,lingbotworld}.
Retrieval-based methods select historical frames or cached features using camera overlap, co-visibility, pose, or learned relevance~\cite{worldplay,matrixgame3,contextasmemory,worldmem,memcam,worldkv,reworld,packforce}.
Geometry-grounded methods use spatial structure to retrieve relevant historical views or patches~\cite{vmem,memoryforcing,matrixgame35}, or render and reproject stored scene evidence into the requested view~\cite{gen3c,longspatialmemory,mosaicmem,lsmworld,worldinworld}.
Camera-aware positional alignment relates historical tokens to the target viewpoint~\cite{ucm}, while layer-selective routing directs retrieved historical K/V states to the generator's memory-sensitive layers~\cite{layerrecall}.
History packing, latent compression, and sparse routing increase the amount of directly accessible evidence under a fixed context budget~\cite{yume,worldpack,relic,contextmaster,ringforcing}.
These approaches provide historical visual states or retained features as context for generation.

Other approaches learn an internal memory representation before generation reads the history. Recurrent and state-space video models carry compact summaries across chunks, while parameter-based memories retain information in adapted hidden states or model weights~\cite{statespacediffuser,videossm,infiniteworld,sanawm,xia2026loci,arl2,hybridforcing,tttvideo,memoryexperts}. Learned history encoders compress observations into memory tokens for attention-based or geometry-aware readout~\cite{wei2026gimworld,car,worldcrafter,hydra}. Other designs learn dedicated memory-conditioning branches or query-token representations~\cite{memorizewhenneeded,memlearner}. Temporal addressing makes compressed historical representations accessible over long rollouts~\cite{worldtrace}. These methods construct learned internal memory for subsequent generation.

JanusWorld takes a distinct design point within the learned-memory route. It uses the pretrained DiT itself for both memory writing and memory-conditioned generation. Each observed chunk becomes a compact memory block, and joint prediction and reconstruction train the shared representation without a separate memory encoder.

%% file: sec/3_method.tex
\section{Method}
\label{sec:method}

\subsection{Overview}
\label{sec:unified_framework}

As shown in \cref{fig:pipeline}, \methodname{} uses a pretrained video diffusion transformer, denoted by DiT $f_\theta$, to generate videos chunk by chunk with persistent memory.
Each chunk is represented by $N$ latent tokens $X_i\in\mathbb{R}^{N\times d}$ and compressed into a memory block $M_i\in\mathbb{R}^{K\times d}$, where $d$ is the token feature dimension and $K\ll N$.
After $H$ chunks, the model retains the memory bank $\mathcal{M}_H=[M_1,\ldots,M_H]$ in place of video tokens, where brackets denote token concatenation.

The same DiT learns to form memory from observed chunks and use it to generate future chunks, without a separate history encoder or retrieval module.
Writing and generation share the DiT parameters $\theta$, with input sequences and attention masks tailored to each operation.
For compact notation, $f_\theta$ includes the corresponding output mapping: memory outputs are mapped into reusable input tokens, while video outputs pass through the backbone's velocity head.
We jointly train both operations and integrate memory writing into the final denoising call, so each generated chunk supplies memory for subsequent generation.
Conditioning inputs are omitted for clarity.

\subsection{Memory Writing}
\label{sec:memory_compression}

\paragraph{Chunk compression.}
For a historical chunk with latent tokens $X_i$, we concatenate $X_i$ with a shared set of learnable tokens $Q\in\mathbb{R}^{K\times d}$ and use the outputs at $Q$ as memory.
\begin{equation}
    M_i = f_\theta([Q,X_i],t_{\mathrm{w}})\big|_Q,
    \label{eq:memory_write}
\end{equation}
where $X_i$ denotes the latent tokens of chunk $i$, and $\big|_Q$ selects the outputs at the positions of $Q$.
The writing timestep $t_{\mathrm{w}}$ is fixed to the final denoising timestep used at inference.
The video tokens and $Q$ use bidirectional attention, allowing each memory token to aggregate information from the entire chunk.
The outputs at $Q$ are mapped into the generator's input token space, so the shared DiT can directly read the resulting memory during generation.
Each chunk is encoded independently, allowing historical memory blocks to be constructed in parallel.

\paragraph{Positional encoding.}
Memory tokens retain positions in their source chunk's spatiotemporal coordinate system for rotary positional encoding, abbreviated as RoPE, with temporal indices following the full video timeline.
Writing and generation use these same positions, preserving the relative spatiotemporal offsets between memory and target tokens.

\begin{figure*}[!t]
    \centering
    \includegraphics[width=\textwidth]{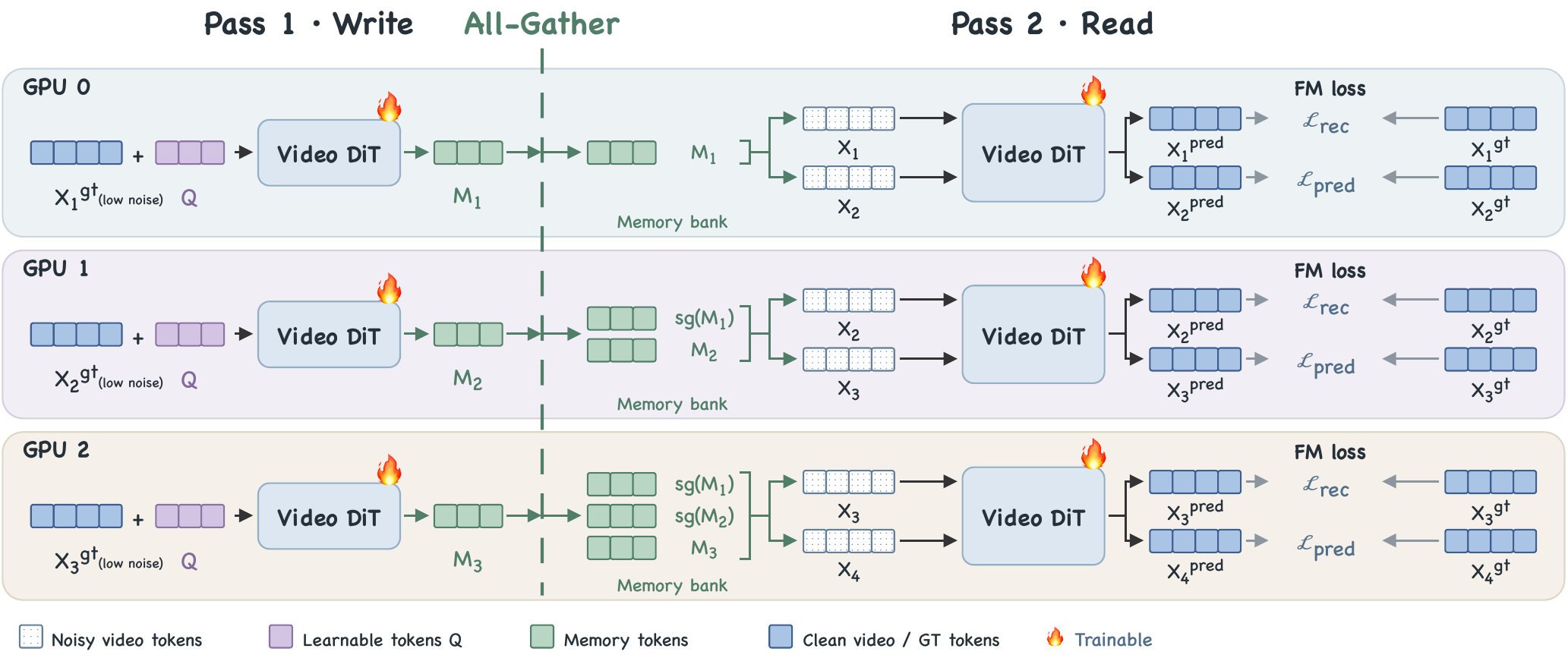}
    \caption{Parallel memory writing and readout during two-pass training. In Pass 1, each GPU encodes a historical chunk with added low noise into memory, and all-gather exchanges the memory blocks. In Pass 2, each GPU reads its history prefix to reconstruct the current chunk and predict the next from noisy targets. The two losses train the shared DiT and memory tokens. Earlier blocks are detached within each readout branch, as marked by $\operatorname{sg}$.}
    \label{fig:training}
\end{figure*}

\subsection{Memory-Conditioned Generation}
\label{sec:memory_conditioned_generation}

Given a memory bank $\mathcal{M}_H$ and a noisy target chunk $X_{j,t}$, the DiT predicts flow velocity conditioned on memory:
\begin{equation}
    v_\theta(X_{j,t},t\mid\mathcal{M}_H) = f_\theta([\mathcal{M}_H,X_{j,t}],t)\big|_{X_j},
    \label{eq:memory_read}
\end{equation}
where $X_{j,t}$ denotes chunk $j$ at noise level $t$ and the video outputs are flow velocities.

The attention mask allows target tokens to attend to memory tokens but prevents memory tokens from attending to the target.
Target tokens attend jointly to the retained memory blocks and to one another, combining historical information as they are denoised.

For camera control, a camera-attention branch parallel to the backbone's self-attention incorporates camera intrinsics and extrinsics through PRoPE~\cite{prope}.
Memory tokens retain their source-camera information, allowing the generator to relate historical observations to the requested viewpoint.

\subsection{Inference and Training}
\label{sec:training_inference}

\paragraph{Inference.}
As shown in \cref{fig:pipeline}, we generate chunks sequentially, starting each new chunk $X_{H+1}$ from noise and denoising it conditioned on $\mathcal{M}_H$ at every step.
The preceding denoising calls generate the current chunk using historical memory.
Only in the final DiT call do we add $Q$ with the current chunk's memory positions to perform denoising and memory writing together.
The attention mask lets $Q$ attend only to the current video tokens, while the video tokens attend to historical memory, one another, and $Q$.
Restricting $Q$ to the current chunk matches the independent chunk encoding described below.
This call simultaneously produces the final velocity prediction at the video positions and the new memory block $M_{H+1}$ at the positions of $Q$.
We append this block to the bank for subsequent generation, incorporating memory writing into denoising without a separate encoding call.
We cap the memory bank at a fixed capacity to bound computation during long-horizon generation.
Once the bank reaches this limit, a sliding window evicts the oldest memory blocks as new ones are appended, retaining memory of the most recent chunks.

\paragraph{Two-pass training.}
As shown in \cref{fig:training}, two-pass training separates independent memory writing from prefix-conditioned readout, allowing multiple history prefixes to be supervised in parallel.
At inference, memory is written from the final-step latent rather than a clean video.
To align training with inference, we add the same low noise to each ground-truth historical chunk before encoding it in parallel.
Each GPU writes a different chunk in Pass 1 and gathers memory blocks for its own history prefix through all-gather.
In Pass 2, the same DiT reads this prefix for two complementary tasks using \cref{eq:memory_read}.
Future prediction generates the next chunk $X_{i+1}$ from memory of chunks $X_1,\ldots,X_i$, training memory to support subsequent generation.
Historical reconstruction recovers the observed chunk $X_i$ from the same memory bank, training the compact representation to preserve its source content.
Thus, the bank includes memory of the reconstruction target $X_i$, while the prediction target $X_{i+1}$ lies beyond the observed prefix.
To limit the memory needed for backpropagation, each prefix's losses retain a writing gradient only through its current block:
\begin{equation}
    \mathcal{M}_i = [\operatorname{sg}(M_1),\ldots,\operatorname{sg}(M_{i-1}),M_i],
    \label{eq:truncated_bank}
\end{equation}
where $\operatorname{sg}$ denotes the stop-gradient operation applied to earlier blocks within this readout branch.
Each chunk's writing path remains trainable through the losses of its own prefix.
Reconstruction and prediction use separate readout sequences to prevent information leakage between targets.

\paragraph{Training objective.}
Both tasks use the same flow-matching objective with different target chunks.
For a clean target $X$, we sample a noise level $t\in[0,1]$ following the backbone's training schedule and perturb it as $X_t=(1-t)X+t\epsilon$, where $\epsilon\sim\mathcal{N}(0,I)$.
The target velocity is $v_t^*=\epsilon-X$, and the DiT uses flow-matching loss
\begin{equation}
    \mathcal{L}_{\mathrm{FM}}(X\mid\mathcal{M}_i) = \mathbb{E}_{t,\epsilon}\bigl[\|v_\theta(X_t,t\mid\mathcal{M}_i)-v_t^*\|_2^2\bigr].
    \label{eq:fm_loss}
\end{equation}
For prefix $i$, setting $X=X_{i+1}$ gives the future prediction loss $\mathcal{L}_{\mathrm{pred}}^{(i)}$, while $X=X_i$ gives the historical reconstruction loss $\mathcal{L}_{\mathrm{rec}}^{(i)}$, corresponding to the branches in Fig.~\ref{fig:training}.
The total loss averages their equal-weight sum over all prefixes:
\begin{equation}
    \mathcal{L} = \frac{1}{H}\sum_{i=1}^{H}\Bigl[
    \underbrace{\mathcal{L}_{\mathrm{FM}}(X_{i+1}\mid\mathcal{M}_i)}_{\mathcal{L}_{\mathrm{pred}}^{(i)}}
    +\underbrace{\mathcal{L}_{\mathrm{FM}}(X_i\mid\mathcal{M}_i)}_{\mathcal{L}_{\mathrm{rec}}^{(i)}}\Bigr].
    \label{eq:joint_loss}
\end{equation}
For each prefix, both losses update the shared DiT through readout and writing of $M_i$, while this path also trains $Q$.

%% file: sec/4_experiments.tex
\begin{table*}[t]
    \centering
    \caption{Quantitative results on MBench. Higher is better for all metrics. Avg score is the arithmetic mean of the seven metrics. Best results are bold. Second-best results are underlined. Baseline scores are taken from MBench. $\dagger$ indicates 28B total and 14B active parameters.}
    \label{tab:mbench}
    \small
    \setlength{\tabcolsep}{4pt}
    \begin{tabular*}{\textwidth}{@{\extracolsep{\fill}}lccccccccc@{}}
        \toprule
        \multirow{2}{*}{Method} & \multirow{2}{*}{Params} & \multicolumn{2}{c}{Object} & \multicolumn{2}{c}{Spatial} & \multicolumn{2}{c}{Rendering} & Interaction & \multirow{2}{*}{Avg score} \\
        \cmidrule(lr){3-4}\cmidrule(lr){5-6}\cmidrule(lr){7-8}\cmidrule(lr){9-9}
        & & Geometry & Texture & Epipolar & Reprojection & Lighting & Style & Action & \\
        \midrule
        Matrix-Game 2.0~\cite{matrixgame2} & 1.3B & 14.62 & 28.99 & 14.78 & 3.08 & 38.79 & 73.78 & 47.86 & 31.70 \\
        Matrix-Game 3.0~\cite{matrixgame3} & 5B & 44.15 & 58.22 & 61.99 & 32.86 & 62.06 & 95.17 & 81.93 & 62.34 \\
        HY-WorldPlay~\cite{worldplay} & 8B & 47.12 & \underline{68.54} & \textbf{83.86} & \underline{68.17} & \underline{82.67} & \underline{98.23} & 85.69 & \underline{76.33} \\
        Yume-1.5~\cite{yume15} & 5B & \underline{60.96} & 49.99 & 51.86 & 24.55 & 51.21 & 92.05 & 62.20 & 56.12 \\
        LingBot-World~\cite{lingbotworld} & 28B$^\dagger$ & 33.20 & 44.54 & 22.12 & 7.57 & 40.06 & 85.87 & 63.32 & 42.38 \\
        Infinite-World~\cite{infiniteworld} & 1.3B & 35.70 & 61.88 & 74.04 & 61.51 & 62.63 & 96.87 & \textbf{86.37} & 68.43 \\
        \midrule
        \methodname{} & 5B & \textbf{76.43} & \textbf{68.78} & \underline{78.23} & \textbf{80.88} & \textbf{97.97} & \textbf{98.60} & \underline{86.35} & \textbf{83.89} \\
        \bottomrule
    \end{tabular*}
\end{table*}

\begin{table}[t]
    \centering
    \caption{Quantitative results on first-person MIND. Best results are bold. Second-best results are underlined. Baseline metrics are taken from the results reported in LOCI~\cite{xia2026loci}. We report only models evaluated on all MIND samples.}
    \label{tab:mind}
    \small
    \setlength{\tabcolsep}{3.5pt}
    \begin{tabular*}{\columnwidth}{@{\extracolsep{\fill}}lcccc@{}}
        \toprule
        Method & MSE $\downarrow$ & PSNR $\uparrow$ & SSIM $\uparrow$ & LPIPS $\downarrow$ \\
        \midrule
        Alaya-EVOKE~\cite{alayaevoke} & 0.088 & 11.14 & 0.347 & 0.710 \\
        LingBot-World~\cite{lingbotworld} & 0.096 & 11.33 & 0.331 & 0.703 \\
        AlayaWorld~\cite{alayaworld} & 0.091 & 11.33 & 0.358 & 0.683 \\
        SSM~\cite{videossm} & 0.080 & 11.96 & 0.395 & 0.744 \\
        FramePack~\cite{framepack} & 0.076 & 12.04 & 0.376 & 0.706 \\
        Context-as-Memory~\cite{contextasmemory} & 0.071 & 12.50 & 0.392 & 0.695 \\
        HY-WorldPlay~\cite{worldplay} & 0.071 & 12.54 & 0.398 & 0.715 \\
        GIM-World~\cite{wei2026gimworld} & 0.061 & 13.40 & 0.414 & \underline{0.630} \\
        LOCI~\cite{xia2026loci} & \underline{0.046} & \underline{14.36} & \underline{0.464} & 0.643 \\
        \midrule
        \methodname{} & \textbf{0.038} & \textbf{15.41} & \textbf{0.504} & \textbf{0.525} \\
        \bottomrule
    \end{tabular*}
\end{table}

\begin{figure*}[!t]
    \centering
    \includegraphics[width=\textwidth]{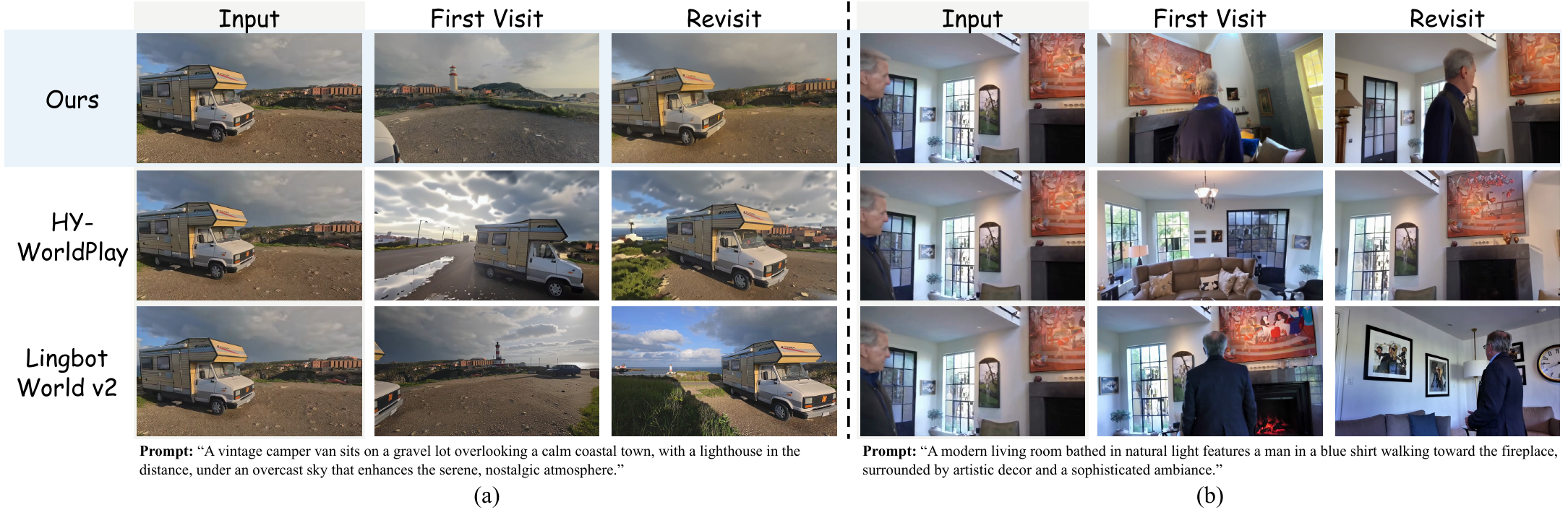}
    \caption{Scene consistency during exploration and revisit on MBench. Columns show the input, first visit, and revisit for \textbf{(a)} an outdoor scene with a camper van and \textbf{(b)} an indoor scene with a moving person. \methodname{} preserves the camper van's placement and the room layout across the changing views.}
    \label{fig:mbench_qualitative}

    \medskip
    \includegraphics[width=\textwidth]{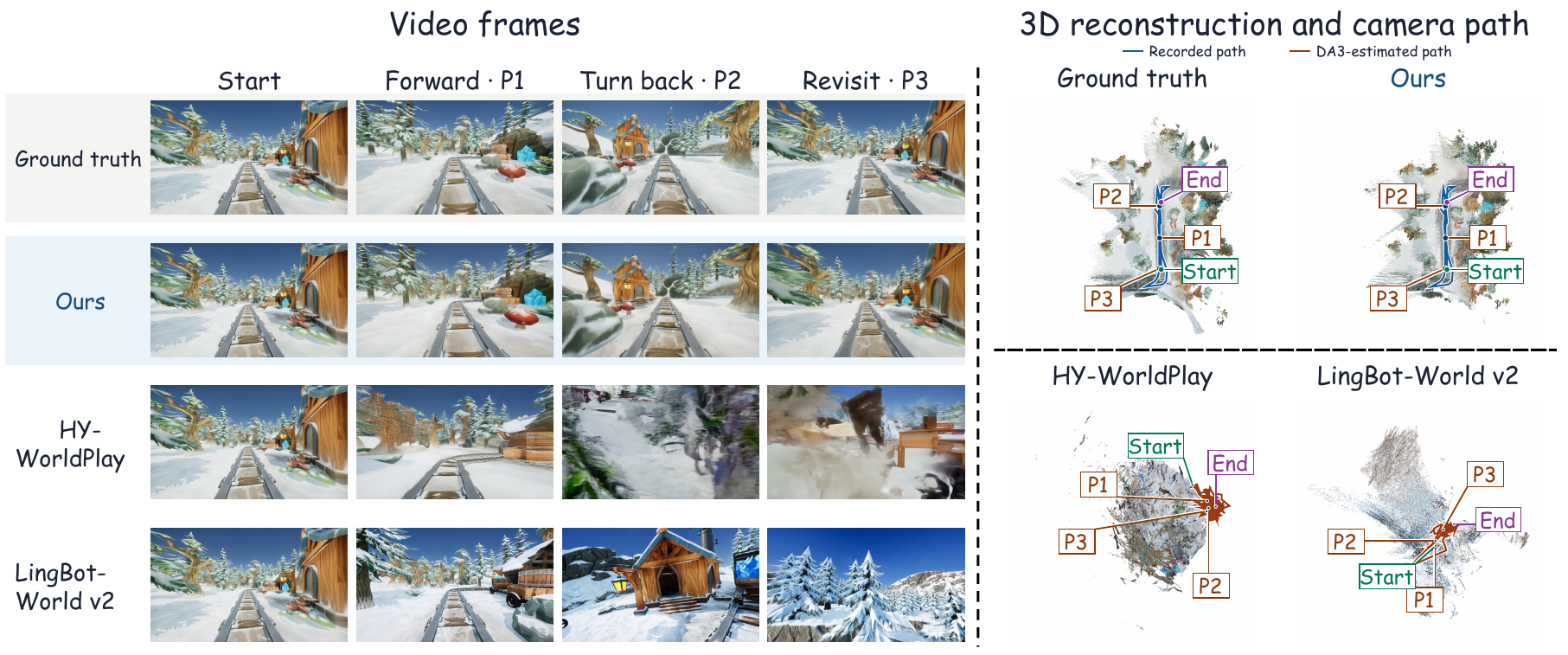}
    \caption{Long-horizon prediction on MIND. Left columns show the start, the forward view at P1, the turn back at P2, and the revisit to P3. The right panel shows 3D reconstructions and camera paths for the ground truth and each method. P1--P3 mark locations along the paths. On revisit, \methodname{} recovers the arrangement of the railway tracks and the wooden building on the right.}
    \label{fig:mind_qualitative}
\end{figure*}

\section{Experiments}
\label{sec:experiments}

Our experiments are organized as follows: in Sec.~\ref{sec:experimental_setup}, we introduce the experimental setup. In Sec.~\ref{sec:quantitative_results}, we present quantitative results. In Sec.~\ref{sec:qualitative_results}, we show qualitative comparisons. In Sec.~\ref{sec:ablation_studies}, we examine key design choices through ablation studies.

\subsection{Experimental Setup}
\label{sec:experimental_setup}

\paragraph{Implementation.}
We implement \methodname{} using Wan2.2-TI2V-5B~\cite{wan} as the pretrained backbone and train on data curated by SolarWM~\cite{solarwm}.
The same DiT parameters are shared between memory writing and memory-conditioned generation and are jointly optimized together with the learnable memory tokens.
We fine-tune the full backbone for 40k steps on 16 NVIDIA A800 GPUs.
Training uses AdamW~\cite{adamw} with a backbone learning rate of $10^{-5}$, a $10\times$ learning rate for the camera-attention branch, and weight decay $0.01$.
We enable gradient checkpointing~\cite{gradientcheckpointing} to accommodate long historical contexts during training.
Each chunk contains $N=7{,}800$ video latent tokens, while its memory block uses only $K=500\ll N$ tokens.
We cap the memory bank at a token budget equivalent to fewer than 20 latent frames, broadly matching prior work~\cite{contextasmemory,worldplay,wei2026gimworld,infiniteworld} for a fair comparison.

\paragraph{Benchmarks.}
We evaluate persistent visual memory on MBench~\cite{zhang2026mbench} and MIND~\cite{ye2026mind}.
MBench evaluates memory consistency across diverse scenes with simple revisit trajectories.
On MBench, we focus on static object and scene consistency during exploration and revisits, and report the average score over the object, spatial, rendering, and interaction dimensions.
MIND further evaluates how effectively memory supports accurate future prediction along more complex camera trajectories over longer horizons.
On MIND, we report MSE, PSNR, SSIM~\cite{ssim}, and LPIPS~\cite{lpips}.

\subsection{Quantitative Results}
\label{sec:quantitative_results}

\paragraph{MBench.}
\cref{tab:mbench} compares \methodname{} with six action-conditioned world models on revisit consistency and action control.
\methodname{} achieves the highest average score of 83.89, exceeding the strongest baseline, HY-WorldPlay, by 7.56 points.
It ranks first on five of the seven metrics and second on the remaining two.
The strongest separation appears in structural and photometric consistency: its object geometry score of 76.43 is 15.47 points above the best baseline, while its lighting score of 97.97 is 15.30 points higher.
Reprojection reaches 80.88 and leads the table by 12.71 points. The epipolar score of 78.23 ranks second, reinforcing the strong spatial consistency.
Geometry and reprojection evaluate whether the scene returns to a compatible spatial configuration. Lighting and style measure the stability of its appearance. JanusWorld is strong across both groups.
The action score of 86.35 is within 0.02 points of the best result, showing that the consistency gains are obtained while retaining accurate camera control.
JanusWorld uses a 5B backbone and surpasses the 8B HY-WorldPlay average and the 28B LingBot-World~\cite{lingbotworld} model by 7.56 and 41.51 points. The result shows the value of the memory design beyond parameter scale.

\paragraph{MIND.}
\cref{tab:mind} compares \methodname{} with memory-based video generators and interactive world models on first-person MIND trajectories.
\methodname{} achieves the best results across all four metrics, with a PSNR of 15.41 and an LPIPS of 0.525.
Compared with the strongest baseline for each metric, it reduces MSE from 0.046 to 0.038, a reduction of about 17\%. It improves PSNR by 1.05\,dB and increases SSIM from 0.464 to 0.504, an 8.6\% improvement. It reduces LPIPS from 0.630 to 0.525, a 16.7\% reduction.
The gains in SSIM and LPIPS show that predicted frames better preserve scene structure and appearance.
MIND requires predicting subsequent video from an observed prefix, so these gains show that memory preserves scene content and supports accurate prediction under camera motion.

\subsection{Qualitative Results}
\label{sec:qualitative_results}

\paragraph{MBench.}
\Cref{fig:mbench_qualitative} compares exploration and revisits on MBench.
In \cref{fig:mbench_qualitative}(a), \methodname{} reveals the lighthouse and gravel lot and restores the camper van's position relative to distant buildings on revisit.
With camera-based retrieval, HY-WorldPlay instead reproduces a similar van on the right during the first visit, placing historical content at a spatially inconsistent location.
In \cref{fig:mbench_qualitative}(b), LingBot-World v2~\cite{lingbotworldv2} changes the room layout on revisit, while \methodname{} preserves the windows, fireplace, and painting and keeps the turning person recognizable.

\paragraph{MIND.}
\Cref{fig:mind_qualitative} shows how our method preserves the layout of a snow-covered railway scene across a long rollout.
When the view turns back at P2, the rock, the mushroom, and the building on the left occupy positions consistent with the scene geometry shown at Start and P1.
HY-WorldPlay produces a blurred, tilted view, while LingBot-World v2 hallucinates a wooden building absent from the scene.
On the revisit to P3, the railway tracks, the wooden building on the right, and the surrounding snowbanks retain the same relative layout as at the start.

\begin{table}[t]
    \centering
    \caption{Effect of weight sharing and pretrained initialization on memory writing. Shared indicates that the writer and generator use the same DiT weights. Pretrained init indicates that the writer is initialized with the pretrained video DiT.}
    \label{tab:writer_ablation}
    \small
    \setlength{\tabcolsep}{4pt}
    \renewcommand{\arraystretch}{1.1}
    \begin{tabular*}{\columnwidth}{@{\extracolsep{\fill}}cccccc@{}}
        \toprule
        \multirow{2}{*}{Shared} & \multirow{2}{*}{\shortstack{Pretrained\\init}} & \multirow{2}{*}{Params} & MBench & \multicolumn{2}{c}{MIND} \\
        \cmidrule(lr){4-4}\cmidrule(lr){5-6}
        & & & Avg $\uparrow$ & PSNR $\uparrow$ & LPIPS $\downarrow$ \\
        \midrule
        $\times$ & $\times$ & 10B & 71.66 & 12.60 & 0.674 \\
        $\times$ & $\checkmark$ & 10B & 81.20 & 14.82 & 0.553 \\
        $\checkmark$ & $\checkmark$ & \textbf{5B} & \textbf{83.89} & \textbf{15.41} & \textbf{0.525} \\
        \bottomrule
    \end{tabular*}
\end{table}

\begin{figure}[t]
    \centering
    \includegraphics[width=\linewidth]{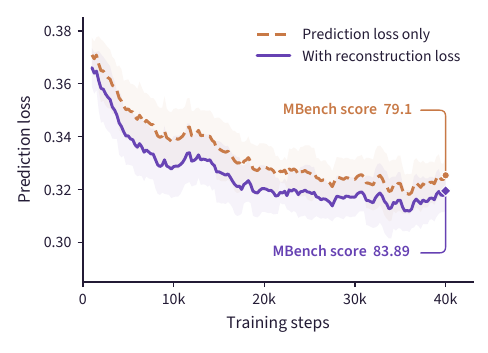}
    \caption{Effect of reconstruction supervision on prediction loss and MBench score.}
    \label{fig:reconstruction_loss}
\end{figure}
\begin{figure}[t]
    \centering
    \includegraphics[width=\linewidth]{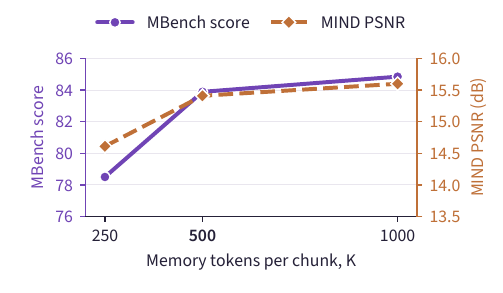}
    \caption{Effect of memory-token budget on scene consistency and prediction accuracy.}
    \label{fig:memory_capacity}
\end{figure}

\subsection{Ablation Studies}
\label{sec:ablation_studies}

We examine the memory writer, reconstruction supervision, and memory capacity.
For the writer and capacity comparisons, we hold the training data, optimization steps, and evaluation settings fixed.

\vspace{-6pt}
\paragraph{Memory writer.}
\Cref{tab:writer_ablation} compares initialization and weight sharing with the writer architecture and memory-token budget fixed.
For an independent writer, pretrained initialization improves MBench by 9.54 points and MIND PSNR by 2.22\,dB over random initialization, showing that generative priors benefit memory construction.
With pretrained initialization, sharing further improves these metrics by 2.69 points and 0.59\,dB while reducing total parameters from 10B to 5B.
These results support jointly learning memory formation and use in the generator's feature space, with stronger performance and fewer parameters.

\vspace{-6pt}
\paragraph{Reconstruction supervision.}
Reconstruction supervision improves both predictive learning and scene consistency.
We compare prediction-only and joint prediction-reconstruction training with all other settings held fixed.
As shown in \cref{fig:reconstruction_loss}, adding reconstruction lowers prediction loss and raises the MBench score from 79.10 to 83.89.
Preserving observed content therefore reinforces the memory used for future prediction, making reconstruction and generation complementary learning signals.

\vspace{-6pt}
\paragraph{Memory capacity.}
Using $K=500$ tokens per chunk captures most of the gains from increasing memory capacity.
We vary $K$ across 250, 500, and 1,000 while keeping the shared writer, joint objective, and historical span fixed.
In \cref{fig:memory_capacity}, increasing $K$ from 250 to 500 raises the MBench score from 78.50 to 83.89 and MIND PSNR from 14.61 to 15.41.
Doubling the budget again yields smaller gains of 0.96 points and 0.19\,dB.
This diminishing return motivates our default of 500 tokens, balancing generation quality with compact historical context.

%% file: sec/5_conclusion.tex
\section{Conclusion}
\label{sec:conclusion}

We presented \methodname{}, which unifies persistent memory and video generation within a pretrained DiT.
The shared backbone uses its generative priors to form compact memory in the feature space where it is later read.
Two-pass training enables parallel memory writing with prediction and reconstruction supervision, while inference integrates writing into the final denoising call.
Experiments on MBench and MIND demonstrate stronger scene consistency and future prediction with compact historical context.

%% file: references.bib
@article{chen2024diffusionforcing,
  title={Diffusion forcing: Next-token prediction meets full-sequence diffusion},
  author={Chen, Boyuan and Mart{\'\i} Mons{\'o}, Diego and Du, Yilun and Simchowitz, Max and Tedrake, Russ and Sitzmann, Vincent},
  journal={Advances in Neural Information Processing Systems},
  volume={37},
  pages={24081--24125},
  year={2024}
}

@article{huang2025selfforcing,
  title={Self forcing: Bridging the train-test gap in autoregressive video diffusion},
  author={Huang, Xun and Li, Zhengqi and He, Guande and Zhou, Mingyuan and Shechtman, Eli},
  journal={Advances in Neural Information Processing Systems},
  volume={38},
  pages={167283--167308},
  year={2026}
}

@article{worldmem,
  title={Worldmem: Long-term consistent world simulation with memory},
  author={Xiao, Zeqi and Lan, Yushi and Zhou, Yifan and Ouyang, Wenqi and Yang, Shuai and Zeng, Yanhong and Pan, Xingang},
  journal={Advances in Neural Information Processing Systems},
  volume={38},
  pages={49632--49652},
  year={2026}
}

@inproceedings{contextasmemory,
  title={Context as memory: Scene-consistent interactive long video generation with memory retrieval},
  author={Yu, Jiwen and Bai, Jianhong and Qin, Yiran and Liu, Quande and Wang, Xintao and Wan, Pengfei and Zhang, Di and Liu, Xihui},
  booktitle={Proceedings of the SIGGRAPH Asia 2025 Conference Papers},
  pages={1--11},
  year={2025}
}

@article{framepack,
  title={Frame context packing and drift prevention in next-frame-prediction video diffusion models},
  author={Zhang, Lvmin and Cai, Shengqu and Li, Muyang and Wetzstein, Gordon and Agrawala, Maneesh},
  journal={Advances in Neural Information Processing Systems},
  volume={38},
  pages={30546--30566},
  year={2026}
}

@article{worldpack,
  title={WorldPack: Dynamic Frame Compression for Long-context Video World Modeling},
  author={Oshima, Yuta and Iwasawa, Yusuke and Suzuki, Masahiro and Matsuo, Yutaka and Furuta, Hiroki},
  journal={Transactions on Machine Learning Research},
  year={2026}
}

@article{worldkv,
  title={WorldKV: Efficient World Memory with World Retrieval and Compression},
  author={Yi, Jung and Kim, Minjae and Cho, Paul Hyunbin and Jang, Wooseok and Yun, Sangdoo and Kim, Seungryong},
  journal={arXiv preprint arXiv:2605.22718},
  year={2026}
}

@article{reworld,
  title={Reworld: An interactive world model with long-horizon memory},
  author={Chen, Zhifei and Wang, Luozhou and Shen, Guibao and Yan, Dongyu and Yang, Shuai and Xu, Tianshuo and Du, Yihua and Wang, Wei and Gui, Tianyi and Huang, Lianghua and others},
  journal={arXiv preprint arXiv:2608.23565},
  year={2026}
}

@inproceedings{gen3c,
  title={Gen3c: 3d-informed world-consistent video generation with precise camera control},
  author={Ren, Xuanchi and Shen, Tianchang and Huang, Jiahui and Ling, Huan and Lu, Yifan and Nimier-David, Merlin and M{\"u}ller, Thomas and Keller, Alexander and Fidler, Sanja and Gao, Jun},
  booktitle={2025 IEEE/CVF Conference on Computer Vision and Pattern Recognition (CVPR)},
  pages={6121--6132},
  year={2025},
  organization={IEEE}
}

@inproceedings{vmem,
  title={Vmem: Consistent interactive video scene generation with surfel-indexed view memory},
  author={Li, Runjia and Torr, Philip and Vedaldi, Andrea and Jakab, Tomas},
  booktitle={2025 IEEE/CVF International Conference on Computer Vision (ICCV)},
  pages={25690--25699},
  year={2025},
  organization={IEEE}
}

@article{longspatialmemory,
  title={Video world models with long-term spatial memory},
  author={Wu, Tong and Yang, Shuai and Po, Ryan and Xu, Yinghao and Liu, Ziwei and Lin, Dahua and Wetzstein, Gordon},
  journal={Advances in Neural Information Processing Systems},
  volume={38},
  pages={49371--49393},
  year={2026}
}

@article{mosaicmem,
  title={Mosaicmem: Hybrid spatial memory for controllable video world models},
  author={Yu, Wei and Qian, Runjia and Li, Yumeng and Wang, Liquan and Yin, Songheng and Anthony, Dennis and Ye, Yang and Li, Yidi and Wan, Weiwei and Garg, Animesh and others},
  journal={arXiv preprint arXiv:2603.17117},
  year={2026}
}

@article{lsmworld,
  title={Latent spatial memory for video world models},
  author={Wang, Weijie and Zhao, Haoyu and Yang, Yifan and Chen, Feng and Zhang, Zeyu and He, Yefei and Duan, Zicheng and Chen, Donny Y and Yang, Yuqing and Zhuang, Bohan},
  journal={arXiv preprint arXiv:2606.09828},
  year={2026}
}

@article{memoryforcing,
  title={Memory forcing: Spatio-temporal memory for consistent scene generation on minecraft},
  author={Huang, Junchao and Hu, Xinting and Han, Boyao and Shi, Shaoshuai and Tian, Zhuotao and He, Tianyu and Jiang, Li},
  journal={arXiv preprint arXiv:2510.03198},
  year={2025}
}

@article{hydra,
  title={Out of sight but not out of mind: Hybrid memory for dynamic video world models},
  author={Chen, Kaijin and Liang, Dingkang and Zhou, Xin and Ding, Yikang and Liu, Xiaoqiang and Wan, Pengfei and Bai, Xiang},
  journal={arXiv preprint arXiv:2603.25716},
  year={2026}
}

@article{videossm,
  title={Videossm: Autoregressive long video generation with hybrid state-space memory},
  author={Yu, Yifei and Wu, Xiaoshan and Hu, Xinting and Hu, Tao and Sun, Yangtian and Lyu, Xiaoyang and Wang, Bo and Ma, Lin and Ma, Yuewen and Wang, Zhongrui and others},
  journal={arXiv preprint arXiv:2512.04519},
  year={2025}
}

@inproceedings{tttvideo,
  title={One-minute video generation with test-time training},
  author={Dalal, Karan and Koceja, Daniel and Xu, Jiarui and Zhao, Yue and Han, Shihao and Cheung, Ka Chun and Kautz, Jan and Choi, Yejin and Sun, Yu and Wang, Xiaolong},
  booktitle={2025 IEEE/CVF Conference on Computer Vision and Pattern Recognition (CVPR)},
  pages={17702--17711},
  year={2025},
  organization={IEEE}
}

@inproceedings{memoryexperts,
  title={Composition of memory experts for diffusion world models},
  author={Stapf, Sebastian and Acuaviva, Pablo and Davtyan, Aram and Favaro, Paolo},
  booktitle={International Conference on Learning Representations},
  volume={2026},
  pages={15377--15403},
  year={2026}
}

@article{statespacediffuser,
  title={Statespacediffuser: Bringing long context to diffusion world models},
  author={Savov, Nedko and Kazemi, Naser and Zhang, Deheng and Paudel, Danda Pani and Wang, Xi and Gool, Luc V},
  journal={Advances in Neural Information Processing Systems},
  volume={38},
  pages={68865--68898},
  year={2026}
}

@article{infiniteworld,
  title={Infinite-world: Scaling interactive world models to 1000-frame horizons via pose-free hierarchical memory},
  author={Wu, Ruiqi and He, Xuanhua and Cheng, Meng and Yang, Tianyu and Zhang, Yong and Kang, Zhuoliang and Cai, Xunliang and Wei, Xiaoming and Guo, Chunle and Li, Chongyi and others},
  journal={arXiv preprint arXiv:2602.02393},
  year={2026}
}

@article{sanawm,
  title={Sana-wm: Efficient minute-scale world modeling with hybrid linear diffusion transformer},
  author={Zhu, Haoyi and Liu, Haozhe and Zhao, Yuyang and Ye, Tian and Chen, Junsong and Yu, Jincheng and He, Tong and Han, Song and Xie, Enze},
  journal={arXiv preprint arXiv:2605.15178},
  year={2026}
}

@article{xia2026loci,
  title={LOCI: Spatial Linear Memory for Streaming World Models},
  author={Xia, Ji and Liao, Tingting and Liang, Xuezhi and Li, Hao and Liu, Guangyi},
  journal={arXiv preprint arXiv:2609.40222},
  year={2026}
}

@article{wei2026gimworld,
  title={Geometry-Aware Implicit Memory for Video World Models},
  author={Wei, Zhengxuan and Guo, Xu and Li, Xinghui and Xiang, Xunzhi and Wei, Min and Zhu, Yiran and Wang, Qiulin and Wang, Xintao and Wan, Pengfei and Hou, Xiangwang and others},
  journal={arXiv preprint arXiv:2606.02436},
  year={2026}
}

@article{car,
  title={Compression and Retrieval: Implicit Memory Retrieval for Video World Models},
  author={Peng, Zhan and Ma, Jie and Sun, Huiqiang and Gao, Chong and Xue, Zhijie and Pan, Zhiyu and Cao, Zhiguo and Liang, Jun and Li, Jing},
  journal={arXiv preprint arXiv:2606.23105},
  year={2026}
}

@article{worldcrafter,
  title={WorldCrafter: Consistent video world model with implicit 3D-aware memory},
  author={Yu, Wangbo and Liu, Kunhao and Hu, Wenbo and Yuan, Shenghai and Feng, Chaoran and Zhou, Haiyang and Huang, Yukun and Wang, Yiran and Zhao, Wang and Luo, Yingmin and others},
  journal={arXiv preprint arXiv:2609.24984},
  year={2026}
}

@inproceedings{memlearner,
  title={Memlearner: Learning to query context memory for video world models},
  author={Yu, Jiwen and Gao, Jianxiong and Bai, Jianhong and Qin, Yiran and Huang, Kaiyi and Liu, Quande and Wang, Xintao and Wan, Pengfei and Gai, Kun and Liu, Xihui},
  booktitle={European Conference on Computer Vision},
  pages={96--114},
  year={2026},
  organization={Springer}
}

@inproceedings{ucm,
  title={UCM: Unified modeling of camera control and memory with time-aware positional encoding warping for world models},
  author={Xu, Tian-Xing and Wang, Zi-Xuan and Wang, Guangyuan and Hu, Li and Zhang, Zhongyi and Zhang, Peng and Zhang, Bang and Zhang, Song-Hai},
  booktitle={Proceedings of the Special Interest Group on Computer Graphics and Interactive Techniques Conference Conference Papers},
  pages={1--12},
  year={2026}
}

@article{worldtrace,
  title={Addressable memory for video world models},
  author={Wu, Xindi and Elflein, Sven and Lucas, James and Russakovsky, Olga and Leal-Taix{\'e}, Laura and Paschalidou, Despoina and Lorraine, Jonathan and O{\v{s}}ep, Aljo{\v{s}}a},
  journal={arXiv preprint arXiv:2608.07408},
  year={2026}
}

@article{layerrecall,
  title={Layerrecall: A state-conditioned memory router for long-horizon consistency in video generation},
  author={Ding, Yixuan and Kong, Jiahao and Huang, Wei and Quan, Ruijie and Yang, Yi},
  journal={arXiv preprint arXiv:2608.28460},
  year={2026}
}

@inproceedings{ringforcing,
  title={Ring forcing: Towards precise long-term memory for autoregressive video diffusion},
  author={Xue, Bowen and Feng, Brandon Y and Lin, Chenguo and Lin, Yuchen and Zeng, Yujia and Zhang, Lvmin and Agrawala, Maneesh and Yan, Honglei and Pan, Panwang},
  booktitle={European Conference on Computer Vision},
  pages={225--242},
  year={2026},
  organization={Springer}
}

@article{worldinworld,
  title={World in world: Explore the world with world models},
  author={Song, Chenxi and Yang, Yanming and Zhang, Chi},
  journal={arXiv preprint arXiv:2609.11548},
  year={2026}
}

@article{zhang2026mbench,
  title={Mbench: A comprehensive benchmark on memory capability for video world models},
  author={Zhang, Shengjun and Zhang, Zhang and Huang, Simin and Tang, Zhenyu and Wang, Hanyang and Dai, Chensheng and Chen, Min and Li, Yifan and Li, Yuxin and Chen, Yingjie and others},
  journal={arXiv preprint arXiv:2606.00793},
  year={2026}
}

@article{ye2026mind,
  title={Mind: Benchmarking memory consistency and action control in world models},
  author={Ye, Yixuan and Lu, Xuanyu and Jiang, Yuxin and Gu, Yuchao and Zhao, Rui and Liang, Qiwei and Pan, Jiachun and Zhang, Fengda and Wu, Weijia and Wang, Alex Jinpeng},
  journal={arXiv preprint arXiv:2602.08025},
  year={2026}
}

@article{worldprobe,
  title={WorldProbe: When Video World Models Fall Apart under Long-Horizon Spatial Exploration},
  author={Wang, Minqi and Peng, Jie and Dong, Hejun and Yao, Ruchang and Wang, Puyi and Huang, Siyuan and Zhang, Jihai and Li, Yafu and Dou, Qi and Qu, Xiaoye and others},
  journal={arXiv preprint arXiv:2610.39721},
  year={2026}
}

@article{worldmodels,
  title={World models},
  author={Ha, David and Schmidhuber, J{\"u}rgen},
  journal={arXiv preprint arXiv:1803.10122},
  volume={2},
  number={3},
  pages={440},
  year={2018}
}

@article{dreamerv3,
  title={Mastering diverse domains through world models},
  author={Hafner, Danijar and Pasukonis, Jurgis and Ba, Jimmy and Lillicrap, Timothy},
  journal={arXiv preprint arXiv:2301.04104},
  year={2023}
}

@inproceedings{genie,
  title={Genie: Generative interactive environments},
  author={Bruce, Jake and Dennis, Michael D and Edwards, Ashley and Parker-Holder, Jack and Shi, Yuge and Hughes, Edward and Lai, Matthew and Mavalankar, Aditi and Steigerwald, Richie and Apps, Chris and others},
  booktitle={Forty-first international conference on machine learning},
  year={2024}
}

@inproceedings{gameengine,
  title={Diffusion models are real-time game engines},
  author={Valevski, Dani and Leviathan, Yaniv and Arar, Moab and Fruchter, Shlomi},
  booktitle={International Conference on Learning Representations},
  volume={2025},
  pages={73754--73776},
  year={2025}
}

@article{matrixgame2,
  title={Matrix-game 2.0: An open-source, real-time, and streaming interactive world model},
  author={He, Xianglong and Peng, Chunli and Liu, Zexiang and Wang, Boyang and Zhang, Yifan and Cui, Qi and Kang, Fei and Jiang, Biao and An, Mengyin and Ren, Yangyang and others},
  journal={arXiv preprint arXiv:2508.13009},
  year={2025}
}

@article{worldplay,
  title={Worldplay: Towards long-term geometric consistency for real-time interactive world modeling},
  author={Sun, Wenqiang and Zhang, Haiyu and Wang, Haoyuan and Wu, Junta and Wang, Zehan and Wang, Zhenwei and Wang, Yunhong and Zhang, Jun and Wang, Tengfei and Guo, Chunchao},
  journal={arXiv preprint arXiv:2512.14614},
  year={2025}
}

@article{lingbotworld,
  title={Advancing open-source world models},
  author={Team, Robbyant and Gao, Zelin and Wang, Qiuyu and Zeng, Yanhong and Zhu, Jiapeng and Cheng, Ka Leong and Li, Yixuan and Wang, Hanlin and Xu, Yinghao and Ma, Shuailei and others},
  journal={arXiv preprint arXiv:2601.20540},
  year={2026}
}

@article{lingbotworldv2,
  title={Infinite Worlds with Versatile Interactions},
  author={Gao, Zelin and Wang, Qiuyu and Zhu, Jiapeng and Chen, Jingye and Liu, Zichen and Bai, Qingyan and Wang, Jiahao and Yuan, Yufeng and Wang, Hanlin and Lu, Yichong and others},
  journal={arXiv preprint arXiv:2607.07534},
  year={2026}
}

@article{yume,
  title={Yume: An interactive world generation model},
  author={Mao, Xiaofeng and Lin, Shaoheng and Li, Zhen and Li, Chuanhao and Peng, Wenshuo and He, Tong and Pang, Jiangmiao and Chi, Mingmin and Qiao, Yu and Zhang, Kaipeng},
  journal={arXiv preprint arXiv:2507.17744},
  year={2025}
}

@article{vid2world,
  title={Vid2world: Crafting video diffusion models to interactive world models},
  author={Huang, Siqiao and Wu, Jialong and Zhou, Qixing and Miao, Shangchen and Long, Mingsheng},
  journal={arXiv preprint arXiv:2505.14357},
  year={2025}
}

@article{matrixgame35,
  title={Matrix-game 3.5: Enhancing real-time streaming interactive world models with patch memory},
  author={Qian, Runjia and Wang, Zile and Zhang, Jihai and Zou, Kai and Yu, Wei and Li, Jiaxing and Liu, Zexiang and Li, Yaokun and Kang, Fei and Huang, Kaichen and others},
  journal={arXiv preprint arXiv:2608.29910},
  year={2026}
}

@article{wan,
  title={Wan: Open and advanced large-scale video generative models},
  author={Wan, Team and Wang, Ang and Ai, Baole and Wen, Bin and Mao, Chaojie and Xie, Chen-Wei and Chen, Di and Yu, Feiwu and Zhao, Haiming and Yang, Jianxiao and others},
  journal={arXiv preprint arXiv:2503.20314},
  year={2025}
}

@inproceedings{freenoise,
  title={Freenoise: Tuning-free longer video diffusion via noise rescheduling},
  author={Qiu, Haonan and Xia, Menghan and Zhang, Yong and He, Yingqing and Wang, Xintao and Shan, Ying and Liu, Ziwei},
  booktitle={International Conference on Learning Representations},
  volume={2024},
  pages={5260--5274},
  year={2024}
}

@article{fifo,
  title={Fifo-diffusion: Generating infinite videos from text without training},
  author={Kim, Jihwan and Kang, Junoh and Choi, Jinyoung and Han, Bohyung},
  journal={Advances in Neural Information Processing Systems},
  volume={37},
  pages={89834--89868},
  year={2024}
}

@inproceedings{streamingt2v,
  title={Streamingt2v: Consistent, dynamic, and extendable long video generation from text},
  author={Henschel, Roberto and Khachatryan, Levon and Poghosyan, Hayk and Hayrapetyan, Daniil and Tadevosyan, Vahram and Wang, Zhangyang and Navasardyan, Shant and Shi, Humphrey},
  booktitle={2025 IEEE/CVF Conference on Computer Vision and Pattern Recognition (CVPR)},
  pages={2568--2577},
  year={2025},
  organization={IEEE}
}

@inproceedings{causvid,
  title={From slow bidirectional to fast autoregressive video diffusion models},
  author={Yin, Tianwei and Zhang, Qiang and Zhang, Richard and Freeman, William T and Durand, Fredo and Shechtman, Eli and Huang, Xun},
  booktitle={2025 IEEE/CVF Conference on Computer Vision and Pattern Recognition (CVPR)},
  pages={22963--22974},
  year={2025},
  organization={IEEE}
}

@article{skyreelsv2,
  title={Skyreels-v2: Infinite-length film generative model},
  author={Chen, Guibin and Lin, Dixuan and Yang, Jiangping and Lin, Chunze and Zhu, Junchen and Fan, Mingyuan and Zhang, Hao and Chen, Sheng and Chen, Zheng and Ma, Chengcheng and others},
  journal={arXiv preprint arXiv:2504.13074},
  year={2025}
}

@article{magi1,
  title={Magi-1: Autoregressive video generation at scale},
  author={Teng, Hansi and Jia, Hongyu and Sun, Lei and Li, Lingzhi and Li, Maolin and Tang, Mingqiu and Han, Shuai and Zhang, Tianning and Zhang, WQ and Luo, Weifeng and others},
  journal={arXiv preprint arXiv:2505.13211},
  year={2025}
}

@inproceedings{rollingforcing,
  title={Rolling forcing: Autoregressive long video diffusion in real time},
  author={Liu, Kunhao and Hu, Wenbo and Xu, Jiale and Shan, Ying and Lu, Shijian},
  booktitle={International Conference on Learning Representations},
  volume={2026},
  pages={91177--91196},
  year={2026}
}

@article{longlive,
  title={Longlive: Real-time interactive long video generation},
  author={Yang, Shuai and Huang, Wei and Chu, Ruihang and Xiao, Yicheng and Zhao, Yuyang and Wang, Xianbang and Li, Muyang and Xie, Enze and Chen, Yingcong and Lu, Yao and others},
  journal={arXiv preprint arXiv:2509.22622},
  year={2025}
}

@article{historyguidance,
  title={History-guided video diffusion},
  author={Song, Kiwhan and Chen, Boyuan and Simchowitz, Max and Du, Yilun and Tedrake, Russ and Sitzmann, Vincent},
  journal={arXiv preprint arXiv:2502.06764},
  year={2025}
}

@article{arl2,
  title={Attend Locally, Remember Linearly: Linear Attention as Cross-Frame Memory for Autoregressive Video Diffusion},
  author={Li, Kunyang and Shah, Mubarak and Shang, Yuzhang},
  journal={arXiv preprint arXiv:2605.16579},
  year={2026}
}

@article{hybridforcing,
  title={Long-Horizon Streaming Video Generation via Hybrid Attention with Decoupled Distillation},
  author={Li, Ruibin and Yang, Tao and Ai, Fangzhou and Wu, Tianhe and Wen, Shilei and Peng, Bingyue and Zhang, Lei},
  journal={arXiv preprint arXiv:2604.10103},
  year={2026}
}

@article{cameractrl,
  title={Cameractrl: Enabling camera control for text-to-video generation},
  author={He, Hao and Xu, Yinghao and Guo, Yuwei and Wetzstein, Gordon and Dai, Bo and Li, Hongsheng and Yang, Ceyuan},
  journal={arXiv preprint arXiv:2404.02101},
  year={2024}
}

@inproceedings{motionctrl,
  title={Motionctrl: A unified and flexible motion controller for video generation},
  author={Wang, Zhouxia and Yuan, Ziyang and Wang, Xintao and Li, Yaowei and Chen, Tianshui and Xia, Menghan and Luo, Ping and Shan, Ying},
  booktitle={ACM SIGGRAPH 2024 Conference Papers},
  pages={1--11},
  year={2024}
}

@inproceedings{recammaster,
  title={Recammaster: Camera-controlled generative rendering from a single video},
  author={Bai, Jianhong and Xia, Menghan and Fu, Xiao and Wang, Xintao and Mu, Lianrui and Cao, Jinwen and Liu, Zuozhu and Hu, Haoji and Bai, Xiang and Wan, Pengfei and others},
  booktitle={2025 IEEE/CVF International Conference on Computer Vision (ICCV)},
  pages={14834--14844},
  year={2025},
  organization={IEEE}
}

@article{relic,
  title={Relic: Interactive video world model with long-horizon memory},
  author={Hong, Yicong and Mei, Yiqun and Ge, Chongjian and Xu, Yiran and Zhou, Yang and Bi, Sai and Hold-Geoffroy, Yannick and Roberts, Mike and Fisher, Matthew and Shechtman, Eli and others},
  journal={arXiv preprint arXiv:2512.04040},
  year={2025}
}

@article{packforce,
  title={Pack and force your memory: Long-form and consistent video generation},
  author={Wu, Xiaofei and Zhang, Guozhen and Xu, Zhiyong and Zhou, Yuan and Lu, Qinglin and He, Xuming},
  journal={arXiv preprint arXiv:2510.01784},
  year={2025}
}

@article{memorizewhenneeded,
  title={Memorize When Needed: Decoupled Memory Control for Spatially Consistent Long-Horizon Video Generation},
  author={Guo, Yanjun and Zhang, Zhengqiang and Wang, Pengfei and Liang, Xinyue and Ma, Zhiyuan and Zhang, Lei},
  journal={arXiv preprint arXiv:2604.18215},
  year={2026}
}

@article{memcam,
  title={MemCam: Memory-Augmented Camera Control for Consistent Video Generation},
  author={Gao, Xinhang and Guan, Junlin and Luo, Shuhan and Li, Wenzhuo and Tan, Guanghuan and Wang, Jiacheng},
  journal={arXiv preprint arXiv:2603.26193},
  year={2026}
}

@article{matrixgame3,
  title={Matrix-game 3.0: Real-time and streaming interactive world model with long-horizon memory},
  author={Wang, Zile and Liu, Zexiang and Li, Jiaxing and Huang, Kaichen and Xu, Baixin and Kang, Fei and An, Mengyin and Wang, Peiyu and Jiang, Biao and Wei, Yichen and others},
  journal={arXiv preprint arXiv:2604.08995},
  year={2026}
}

@inproceedings{cameractrl2,
  title={Cameractrl ii: Dynamic scene exploration via camera-controlled video diffusion models},
  author={He, Hao and Yang, Ceyuan and Lin, Shanchuan and Xu, Yinghao and Wei, Meng and Gui, Liangke and Zhao, Qi and Wetzstein, Gordon and Jiang, Lu and Li, Hongsheng},
  booktitle={2025 IEEE/CVF International Conference on Computer Vision (ICCV)},
  pages={13416--13426},
  year={2025},
  organization={IEEE}
}

@inproceedings{ucpe,
  title={Unified camera positional encoding for controlled video generation},
  author={Zhang, Cheng and Li, Boying and Wei, Meng and Cao, Yan-Pei and Gambardella, Camilo and Phung, Dinh and Cai, Jianfei},
  booktitle={Proceedings of the IEEE/CVF Conference on Computer Vision and Pattern Recognition},
  pages={38027--38037},
  year={2026}
}

@article{prope,
  title={Cameras as relative positional encoding},
  author={Li, Ruilong and Yi, Brent and Liu, Junchen and Gao, Hang and Ma, Yi and Kanazawa, Angjoo},
  journal={Advances in Neural Information Processing Systems},
  volume={38},
  pages={15984--16009},
  year={2026}
}

@inproceedings{gamefactory,
  title={GameFactorly: Creating New Games with Generative Interactive Videos},
  author={Yu, Jiwen and Qin, Yiran and Wang, Xintao and Wan, Pengfei and Zhang, Di and Liu, Xihui},
  booktitle={2025 IEEE/CVF International Conference on Computer Vision (ICCV)},
  pages={11590--11599},
  year={2025},
  organization={IEEE}
}

@article{contextmaster,
  title={Contextmaster: Interactive multi-shot video creation via fixed-budget sparse context routing},
  author={Guo, Xu and Wei, Zhengxuan and Li, Xinghui and Huang, Hanzhuo and Liu, Xinyu and Luo, Xiangyang and Wei, Min and Zhu, Yiran and Wang, Qiulin and Xu, Yulong and others},
  journal={arXiv preprint arXiv:2608.04956},
  year={2026}
}

@article{solarwm,
  title={SolarWM: Open Data and Scalable Training for Long-Horizon Video World Models},
  author={Huang, Junchao and Fang, Guian and Qian, Shengju and Kong, Xianghao and Zhao, Zhuoran and Huang, Wei and Du, Yihua and Zhang, Zixin and Cui, Justin and Gu, Yuchao and others},
  journal={arXiv preprint arXiv:2609.02886},
  year={2026}
}

@article{yume15,
  title={Yume-1.5: a text-controlled interactive world generation model},
  author={Mao, Xiaofeng and Li, Zhen and Li, Chuanhao and Xu, Xiaojie and Ying, Kaining and He, Tong and Pang, Jiangmiao and Qiao, Yu and Zhang, Kaipeng},
  journal={arXiv preprint arXiv:2512.22096},
  year={2025}
}

@article{alayaworld,
      title={{AlayaWorld: Interactive Long-Horizon World Modeling - Full Technical Report (v1.1)}},
      author={AlayaWorld Team and Kaipeng Zhang and Chuanhao Li and Yifan Zhan and Yongtao Ge and Yuanyang Yin and Jiaming Tan and Kang He and Liaoyuan Fan and Mingliang Zhai and Ruicong Liu and Xiaojie Xu and Xuangeng Chu and Zhen Li and Zhengyuan Lin and Zhixiang Wang and Zian Meng and Zihui Gao},
      journal={arXiv preprint arXiv:2608.13492},
      year={2026},
      eprint={2608.13492},
      archivePrefix={arXiv},
      primaryClass={cs.AI},
      url={https://arxiv.org/abs/2608.13492},
}

@article{alayaevoke,
  title={Alaya-EVOKE: From linear-scaling supervision to endless world},
  author={Yin, Yuanyang and Wang, Gongxuan and Zhan, Yifan and Li, Chuanhao and Zhang, Kaipeng and Zhao, Feng},
  journal={arXiv preprint arXiv:2608.13546},
  year={2026}
}

@article{gradientcheckpointing,
  title={Training deep nets with sublinear memory cost},
  author={Chen, Tianqi and Xu, Bing and Zhang, Chiyuan and Guestrin, Carlos},
  journal={arXiv preprint arXiv:1604.06174},
  year={2016}
}

@inproceedings{adamw,
  title     = {Decoupled Weight Decay Regularization},
  author    = {Loshchilov, Ilya and Hutter, Frank},
  booktitle = {International Conference on Learning Representations},
  year      = {2019},
  url       = {https://openreview.net/forum?id=Bkg6RiCqY7}
}

@inproceedings{lpips,
  title={The unreasonable effectiveness of deep features as a perceptual metric},
  author={Zhang, Richard and Isola, Phillip and Efros, Alexei A and Shechtman, Eli and Wang, Oliver},
  booktitle={2018 IEEE/CVF conference on computer vision and pattern recognition},
  pages={586--595},
  year={2018},
  organization={IEEE}
}

@article{ssim,
  title={Image quality assessment: from error visibility to structural similarity},
  author={Wang, Zhou and Bovik, Alan C and Sheikh, Hamid R and Simoncelli, Eero P},
  journal={IEEE transactions on image processing},
  volume={13},
  number={4},
  pages={600--612},
  year={2004},
  publisher={IEEE}
}
